\documentclass{article}

\PassOptionsToPackage{numbers, sort&compress}{natbib}
\usepackage[preprint]{neurips_2026}

\usepackage[utf8]{inputenc} 
\usepackage[T1]{fontenc}    
\usepackage{hyperref}       
\usepackage{url}            
\usepackage{booktabs}       
\usepackage{amsfonts}       
\usepackage{nicefrac}       
\usepackage{microtype}      
\usepackage{xcolor}         

\usepackage{graphicx}
\usepackage{amsmath}
\usepackage{amssymb}

\title{An Empirical Study of Nonparametric Replay \\ for Few-Shot Robot Manipulation}

\author{
  Sanghwan Jang \\
  POSTECH \\
  \texttt{s.jang@postech.ac.kr} \\
  \And
  Hwanjo Yu \\
  POSTECH \\
  \texttt{hwanjoyu@postech.ac.kr} \\
}

\begin{document}

\maketitle

\begin{abstract}

Despite recent advances in vision-language-action (VLA) models and world action models (WAMs), generalization to unseen tasks and environments remains challenging.
In-context imitation learning (ICIL) addresses this limitation by leveraging demonstrations at test time without updating model parameters.
In this work, we investigate how effectively new tasks can be performed through action retrieval and replay alone.
We consider Pixel-Guided Action Replay (PAR), a nonparametric policy that retrieves and replays action chunks based on pixel-space similarity, without any visual encoder, learned parameters, or prior training.
Our empirical analysis on LIBERO and RoboTwin 2.0 shows that even such a simple policy can produce action sequences consistent with the target task.
These findings highlight the potential of nonparametric replay to provide action priors that ICIL policies could refine for more effective adaptation to unseen tasks and environments.

\end{abstract}

\section{Introduction}
\label{sec:introduction}

A central goal of robot learning is to develop generalist policies capable of performing diverse tasks and adapting to new situations.
Recent advances in vision-language-action (VLA) models \citep{nvidia2025groot, black2025pi05, kim2025oft} and world action models (WAMs) \citep{ye2026dreamzero, kim2026cosmospolicy, li2026causal} have made substantial progress toward this goal.
However, recent evaluations reveal that their ability to generalize to tasks or environments unseen during training remains limited \citep{fang2025intention, fei2026liberoplus, zhang2026wam}.

In-context imitation learning (ICIL) has emerged as a promising approach to addressing this limitation \citep{sridhar2025ricl, jang2026ravla, kang2026bridge}.
By leveraging a small number of demonstrations of the target task at test time, ICIL enables robot policies to adapt to new tasks without updating their parameters.
Several recent ICIL methods achieve this by retrieving demonstration segments relevant to the robot's current observation and using them as context for action prediction.

We explore how a nonparametric policy can perform a new task by retrieving and replaying actions from just a few demonstrations.
Prior work has explored policies that use learned visual features to match the current observation to demonstration frames and then select or combine the corresponding actions \citep{he2026demystifying, grachev2026knn}.
For our analysis, we use \emph{Pixel-Guided Action Replay} (PAR), a nonparametric baseline with no visual encoder or learned parameters.
In its simplest form, PAR compares the current image with demonstration frames in pixel space and replays the action chunk associated with the closest match.
PAR relies solely on the few demonstrations provided at test time and requires no training, even on other tasks in the same domain.

Our empirical analysis on LIBERO \citep{liu2023libero} and RoboTwin~2.0 \citep{chen2026robotwin} shows that PAR can produce action sequences consistent with the target task without any training or learned parameters. These findings highlight the potential of nonparametric replay as a source of action priors for ICIL. By building upon these action priors and refining them to account for differences between the demonstrated and current scenes, ICIL policies could adapt more effectively to unseen tasks and environments.

\section{Method}
\label{sec:method}

\begin{figure*}[t]
    \centering
    \includegraphics[width=\textwidth]{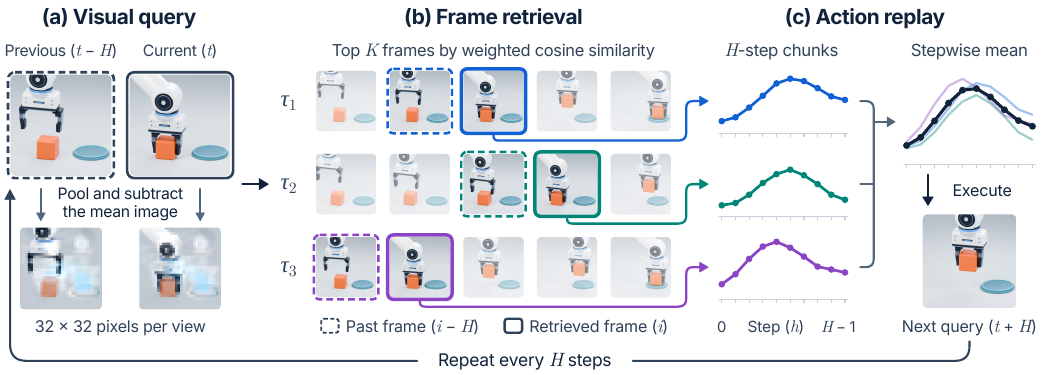}
    \caption{\textbf{Pixel-Guided Action Replay (PAR).}
    (a) For each camera view, PAR pools the RGB images and subtracts the mean image computed across demonstration frames.
    (b) Using the resulting pixel representations, PAR combines cosine similarity scores for the current and previous observations to retrieve the top $K$ demonstration frames.
    (c) It then averages the corresponding action chunks and executes the resulting $H$-step sequence.}
    \label{fig:par}
\end{figure*}

Given $N$ expert demonstrations of a new task, \emph{Pixel-Guided Action Replay} (PAR) uses a short history of visual observations to retrieve matching demonstration frames, as illustrated in Figure~\ref{fig:par}.
It then averages the action chunks starting at the retrieved frames and executes the resulting sequence.
PAR requires no training or learned visual encoder.

\paragraph{Demonstration bank.}
For each task, we store $N$ expert demonstrations in a bank.
Each demonstration $\tau_n = (o_{n,i}, s_{n,i}, a_{n,i})_{i=0}^{T_n-1}$ records the RGB images from $V$ cameras, the robot state, and the action at each step.
We denote the set of all frame indices $(n,i)$ in the bank by $\mathcal{B}$.

\paragraph{Image preprocessing.}
For each camera view $v$, we resize the RGB image to $224 \times 224$ and apply average pooling over non-overlapping $7 \times 7$ regions.
We flatten the resulting $32 \times 32$ RGB image into a vector, denoted by $x_{n,i}^v$ for demonstration frames and $x_t^v$ for the current observation at step $t$.

To reduce the influence of static backgrounds, we compute the mean image across all demonstration frames for each camera view,
\begin{equation}
    \mu^v = \frac{1}{|\mathcal{B}|} \sum_{(n,i) \in \mathcal{B}} x_{n,i}^v.
\end{equation}
We subtract the same mean image from both demonstration frames and the current observation to obtain the retrieval keys $k_{n,i}^v = x_{n,i}^v - \mu^v$ and the query $q_t^v = x_t^v - \mu^v$, respectively.

\paragraph{Frame retrieval.}
At each policy call, we compute the similarity between the current observation and each demonstration frame $(n, i) \in \mathcal{B}$ as a weighted average of cosine similarities across camera views,
\begin{equation}
    s_t(n, i) = \sum_{v = 1}^{V} w_v \cos(q_t^v, k_{n, i}^v),
\end{equation}
where $w_v$ is the weight assigned to view $v$, with $w_v \geq 0$ and $\sum_{v = 1}^{V} w_v = 1$.

To distinguish visually similar stages of a task, we additionally consider past observations.
Since PAR executes $H$ actions between policy calls, we compare the observation at $t - \ell H$ with frame $(n, i - \ell H)$ of the same demonstration.
We aggregate these similarities with exponentially decaying weights to obtain the retrieval score
\begin{equation}
    S_t(n, i) = \sum_{\ell = 0}^{L_t} \lambda^\ell s_{t - \ell H}(n, i - \ell H),
\end{equation}
where $L_t = \min(L, \lfloor t / H \rfloor)$ is the number of previous observations used at step $t$, and $\lambda \in (0, 1)$ controls their contribution.
We denote the set of $K$ frames with the highest retrieval scores by $\mathcal{R}_t \subseteq \mathcal{B}$.

\paragraph{Action replay.}
For each retrieved frame $(n, i) \in \mathcal{R}_t$, we extract up to $H$ consecutive actions starting at step $i$ of demonstration $n$.
If fewer than $H$ actions remain, we pad the chunk with actions that maintain the robot's last pose.
We then average the $K$ retrieved action chunks at each offset $h$,
\begin{equation}
    \bar{a}_{t + h} = \frac{1}{K} \sum_{(n, i) \in \mathcal{R}_t} a_{n, i + h},
    \qquad h = 0, \ldots, H - 1.
\end{equation}
PAR executes the resulting action chunk and repeats the retrieval process with the next observation.
\section{Experiments}
\label{sec:experiments}

\subsection{Implementation Details}

\paragraph{Datasets and demonstration selection.}
Table~\ref{tab:datasets} summarizes the datasets used in our experiments.
We construct a separate retrieval bank for each evaluation task using $N$ expert demonstrations.
We use a fixed sampling order (seed~$0$) across all experiments, so increasing $N$ retains all previously selected demonstrations.

\begin{table*}[htbp]
    \centering
    \caption{\textbf{Dataset statistics.}
    For RoboTwin~2.0, we use the \texttt{demo\_clean} setting.}
    \label{tab:datasets}
    \smallskip
    \small
    \renewcommand{\arraystretch}{1.12}
    \begin{tabular*}{\linewidth}{@{\extracolsep{\fill}}lcc}
        \toprule
        & \textbf{LIBERO} & \textbf{RoboTwin~2.0} \\
        \midrule
        Hugging Face
        & \href{https://huggingface.co/datasets/lerobot/libero}{\texttt{lerobot/libero}}
        & \href{https://huggingface.co/datasets/TianxingChen/RoboTwin2.0}{\texttt{TianxingChen/RoboTwin2.0}} \\
        \midrule
        Tasks & 40 & 50 \\
        Episodes & 1,693 & 2,500 \\
        Total frames & 273,465 & 548,893 \\
        \midrule
        Camera views & 2 & 3 \\
        State dimension & 8 & 14 \\
        Action dimension & 7 & 14 \\
        \bottomrule
    \end{tabular*}
\end{table*}

\paragraph{Default settings.}
Unless otherwise specified, PAR uses $N = 3$ demonstrations per task, retrieves $K = 3$ frames per policy call, and executes $H = 10$ actions before the next call.
Table~\ref{tab:settings} summarizes how PAR combines camera views and past observations on each benchmark.

\begin{table*}[htbp]
    \centering
    \caption{\textbf{Default settings.}}
    \label{tab:settings}
    \smallskip
    \small
    \renewcommand{\arraystretch}{1.12}
    \begin{tabular*}{\linewidth}{@{\extracolsep{\fill}}lcc}
        \toprule
        & \textbf{LIBERO} & \textbf{RoboTwin~2.0} \\
        \midrule
        Camera views & External, wrist & Head, left wrist, right wrist \\
        View weights ($w$) & $(0.5, 0.5)$ & $(0.2, 0.4, 0.4)$ \\
        \midrule
        History length ($L$) & $1$ & $3$ \\
        Past observation times & $t - 10$ & $t - 10,\ t - 20,\ t - 30$ \\
        History decay ($\lambda$) & $0.2$ & $0.7$ \\
        \bottomrule
    \end{tabular*}
\end{table*}

\paragraph{Observation history.}
When comparing the current observation with a demonstration frame, PAR also compares up to $L$ previous observations with earlier frames in the same demonstration at matching temporal offsets.
For example, on RoboTwin~2.0, we additionally compare observations and demonstration frames from 10, 20, and 30 steps earlier, with weights of $\lambda$, $\lambda^2$, and $\lambda^3$, respectively.

At the beginning of each rollout, we use only the available observation history.
If the corresponding frame precedes the start of a demonstration, we assign a similarity of $0.5$.

To avoid redundant computation, we cache the frame-wise similarities $s_t(n, i)$ from the last $L$ policy calls and reuse them in subsequent retrievals.
We reset the cache at the start of each rollout.

\paragraph{Baselines.}
We compare PAR with two simple baselines that retrieve demonstration frames using cosine similarity based solely on the current observation.
\textit{DINOv3} represents each image using the \texttt{[CLS]} token from a pretrained DINOv3 ViT-S+ encoder.
\textit{Pixels} directly compares the $32 \times 32$ pooled RGB images used in PAR without subtracting the mean image.
Both baselines follow the same action replay procedure as PAR.

\subsection{Main Results}

\begin{figure*}[t]
    \centering
    \includegraphics[width=\linewidth]{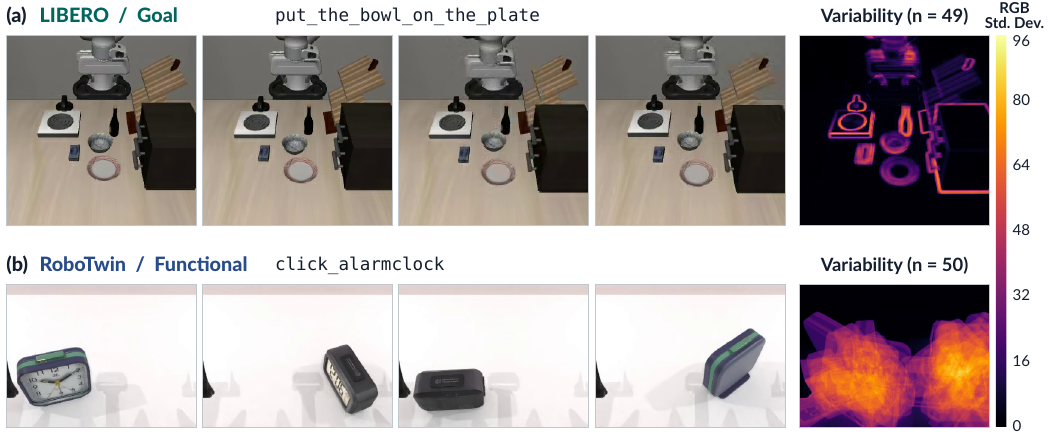}
    \caption{\textbf{Visual variability across demonstrations in LIBERO and RoboTwin~2.0.}
    Each row shows the initial observations from four demonstrations of the same task, followed by a heatmap of pixel-wise RGB standard deviations across all available demonstrations.
    While (a) LIBERO exhibits relatively small variations in object placement, (b) RoboTwin~2.0 shows substantial variations in object appearance, position, and orientation in the illustrated task.}
    \label{fig:variability}
\end{figure*}

Tables~\ref{tab:libero-main} and~\ref{tab:robotwin-main} report the success rates on LIBERO and RoboTwin~2.0, respectively.
On LIBERO, PAR consistently outperforms both \textit{DINOv3} and \textit{Pixels} across all four suites with three demonstrations per task, suggesting that its retrieval strategy better captures task-relevant visual information.
Even with a single demonstration, PAR achieves a success rate of 63.45\%, outperforming \textit{Pixels} with four demonstrations.

Across both benchmarks, performance improves as the number of demonstrations increases, likely because a larger retrieval bank covers a wider range of object configurations and robot trajectories.
However, performance remains limited on RoboTwin~2.0.
As illustrated in Figure~\ref{fig:variability}, object appearance, position, and orientation can vary substantially across demonstrations of the same task.
Such variability, combined with the use of joint-space actions, may limit the applicability of retrieved action sequences to the current scene.

\begin{table*}[htbp]
    \vspace{-8pt}
    \centering
    \caption{\textbf{Success rates (\%) on LIBERO.}
    We evaluate each method with \emph{50 trials per task}.
    $N$ denotes the number of expert demonstrations per task.
    The best result in each column is highlighted in bold.}
    \label{tab:libero-main}
    \smallskip
    \small
    \renewcommand{\arraystretch}{1.12}
    \begin{tabular*}{\linewidth}{@{\extracolsep{\fill}}lcccccc}
        \toprule
        \textbf{Method} & $\boldsymbol{N}$ &
        \textbf{Spatial} & \textbf{Object} &
        \textbf{Goal} & \textbf{Long} & \textbf{Avg.} \\
        \midrule
        DINOv3 & 3 & 35.4 & 55.6 & 48.6 & 16.2 & 38.95 \\
        \midrule
        Pixels & 3 & 60.0 & 64.2 & 63.0 & 30.2 & 54.35 \\
               & 4 & 64.4 & 72.2 & 63.8 & 32.0 & 58.10 \\
        \midrule
        PAR    & 1 & 73.0 & 80.2 & 64.6 & 36.0 & 63.45 \\
               & 2 & \textbf{73.6} & 80.6 & 69.2 & 36.0 & 64.85 \\
               & 3 & 71.4 & \textbf{83.2} & \textbf{78.0}
                   & \textbf{40.0} & \textbf{68.15} \\
        \bottomrule
    \end{tabular*}
\end{table*}

\clearpage

\begin{table*}[htbp]
    \vspace{-6pt}
    \centering
    \caption{\textbf{Success rates (\%) on RoboTwin~2.0.}
    We evaluate each method in the \texttt{demo\_clean} setting with \emph{10 trials per task}.
    $N$ denotes the number of expert demonstrations per task.
    \emph{Avg.} reports the mean success rate across all 50 tasks.
    Table~\ref{tab:robotwin-categories} lists the tasks in each category.}
    \label{tab:robotwin-main}
    \smallskip
    \small
    \renewcommand{\arraystretch}{1.12}
    \begin{tabular*}{\linewidth}{@{\extracolsep{\fill}}lcccccc}
        \toprule
        \textbf{Method} & {\boldmath $N$} &
        \textbf{Direct} & \textbf{Sequential} & \textbf{Bimanual} &
        \textbf{Functional} & \textbf{Avg.} \\
        \midrule
        PAR & 1 & 3.8 & 1.5 & 6.0 & 21.8 & 7.60 \\
            & 2 & 5.6 & 4.6 & 11.0 & 20.9 & 9.80 \\
            & 3 & \textbf{10.0} & \textbf{6.9} & 15.0 & 25.5 & 13.60 \\
            & 4 & 7.5 & 5.4 & \textbf{16.0} & 32.7 & 14.20 \\
            & 5 & 8.1 & 6.2 & 15.0 & \textbf{35.5} & \textbf{15.00} \\
        \bottomrule
    \end{tabular*}
\end{table*}

\subsection{Ablation Study}

For all remaining analyses, we conduct 10 trials per task on all 40 LIBERO tasks and four RoboTwin~2.0 tasks.
For RoboTwin~2.0, we select one task from each category to reflect performance trends across the full benchmark.

\paragraph{Image resolution.}
PAR achieves the highest average success rate at a resolution of
$32 \times 32$ on both LIBERO and the four RoboTwin~2.0 tasks
(Tables~\ref{tab:libero-ablation} and~\ref{tab:robotwin-ablation}).
Increasing the resolution to $64 \times 64$ leads to lower average success rates on both benchmarks.
This may partly stem from differences in spatial pooling, as the input resolution of $224 \times 224$ does not divide evenly into a $64 \times 64$ grid.

\paragraph{Mean subtraction and observation history.}
Both components improve average success rates across the two benchmarks, with the largest gains observed when used together (Tables~\ref{tab:libero-ablation} and~\ref{tab:robotwin-ablation}).
By reducing the influence of static backgrounds, mean subtraction makes task-relevant spatial cues, such as the positions of the gripper and manipulated objects, more salient during retrieval.
Observation history provides complementary temporal cues that help distinguish stages of a task where visually similar observations require different actions.

\begin{table*}[htbp]
    \centering
    \caption{\textbf{Ablation study on LIBERO.}
    We report success rates (\%) over \emph{10 trials per task}.}
    \label{tab:libero-ablation}
    \smallskip
    \small
    \renewcommand{\arraystretch}{1.12}
    \begin{tabular*}{\linewidth}{@{\extracolsep{\fill}}cccccccc}
        \toprule
        \textbf{Resolution} & \textbf{Mean subtraction} & \textbf{History} &
        \textbf{Spatial} & \textbf{Object} & \textbf{Goal} &
        \textbf{Long} & \textbf{Avg.} \\
        \midrule
        $16 \times 16$ & & & 51.0 & 63.0 & 61.0 & 27.0 & 50.50 \\
        $32 \times 32$ & & & 63.0 & 63.0 & 63.0 & 33.0 & 55.50 \\
        $64 \times 64$ & & & 60.0 & 59.0 & 59.0 & 29.0 & 51.75 \\
        \midrule
        $32 \times 32$ & \checkmark & & 63.0 & 76.0 & 72.0 & 40.0 & 62.75 \\
        $32 \times 32$ & & \checkmark & 60.0 & 65.0 & 75.0 & 38.0 & 59.50 \\
        \midrule
        $16 \times 16$ & \checkmark & \checkmark &
        67.0 & 81.0 & 68.0 & \textbf{43.0} & 64.75 \\
        $32 \times 32$ & \checkmark & \checkmark &
        \textbf{72.0} & \textbf{83.0} & \textbf{80.0} &
        \textbf{43.0} & \textbf{69.50} \\
        $64 \times 64$ & \checkmark & \checkmark &
        63.0 & 75.0 & 75.0 & 41.0 & 63.50 \\
        \bottomrule
    \end{tabular*}
\end{table*}

\begin{table*}[htbp]
    \centering
    \caption{\textbf{Ablation study on RoboTwin~2.0.}
    We report success rates (\%) over \emph{10~trials per task}.}
    \label{tab:robotwin-ablation}
    \smallskip
    \small
    \renewcommand{\arraystretch}{1.12}
    \begin{tabular*}{\linewidth}{@{\extracolsep{\fill}}cccccccc}
        \toprule
        \textbf{Resolution} & \textbf{Mean subtraction} & \textbf{History} &
        \textbf{Pot} & \textbf{Basket} & \textbf{Mic} &
        \textbf{Clock} & \textbf{Avg.} \\
        \midrule
        $32 \times 32$ & & &
        30.0 & 10.0 & 10.0 & 0.0 & 12.50 \\
        \midrule
        $32 \times 32$ & \checkmark & &
        20.0 & 10.0 & 20.0 & \textbf{20.0} & 17.50 \\
        $32 \times 32$ & & \checkmark &
        40.0 & 20.0 & 50.0 & 10.0 & 30.00 \\
        \midrule
        $16 \times 16$ & \checkmark & \checkmark &
        50.0 & 20.0 & \textbf{80.0} & \textbf{20.0} & 42.50 \\
        $32 \times 32$ & \checkmark & \checkmark &
        \textbf{60.0} & \textbf{30.0} & 70.0 &
        \textbf{20.0} & \textbf{45.00} \\
        $64 \times 64$ & \checkmark & \checkmark &
        50.0 & 20.0 & 70.0 & 10.0 & 37.50 \\
        \bottomrule
    \end{tabular*}
    \par\smallskip
    {\footnotesize
    \begin{tabular*}{\linewidth}{@{\extracolsep{\fill}}llll}
        \textbf{Pot} & \texttt{move\_can\_pot} (Direct) &
        \textbf{Mic} & \texttt{handover\_mic} (Bimanual) \\
        \textbf{Basket} & \texttt{place\_can\_basket} (Sequential) &
        \textbf{Clock} & \texttt{click\_alarmclock} (Functional) \\
    \end{tabular*}}
\end{table*}

\subsection{Sensitivity Analysis}

\paragraph{View weights and history decay.}
We examine the sensitivity of PAR to view weights $w$ and history decay $\lambda$ (Tables~\ref{tab:libero-sensitivity1} and~\ref{tab:robotwin-sensitivity1}).
The results suggest that the relative importance of different camera views and past observations varies across environments and tasks.

\begin{table*}[htbp]
    \centering
    \caption{\textbf{Sensitivity to view weights and history decay on LIBERO.}
    We report success rates (\%) over \emph{10 trials per task}.
    The first row reports results under the default settings.}
    \label{tab:libero-sensitivity1}
    \smallskip
    \small
    \renewcommand{\arraystretch}{1.12}
    \begin{tabular*}{\linewidth}{@{\extracolsep{\fill}}ccccccc}
        \toprule
        \textbf{View weights} ($w$) & \textbf{History decay} ($\lambda$) &
        \textbf{Spatial} & \textbf{Object} & \textbf{Goal} &
        \textbf{Long} & \textbf{Avg.} \\
        \midrule
        $(0.5, 0.5)$ & $0.2$ & \textbf{72.0} & \textbf{83.0} &
        \textbf{80.0} & 43.0 & \textbf{69.50} \\
        \midrule
        $(0.0, 1.0)$ & $0.2$ & 43.0 & 69.0 & 60.0 & 15.0 & 46.75 \\
        $(0.2, 0.8)$ & $0.2$ & 62.0 & 80.0 & 75.0 & 41.0 & 64.50 \\
        $(0.8, 0.2)$ & $0.2$ & 68.0 & 79.0 & 75.0 & 41.0 & 65.75 \\
        $(1.0, 0.0)$ & $0.2$ & 64.0 & 68.0 & 68.0 & 38.0 & 59.50 \\
        \midrule
        $(0.5, 0.5)$ & $0.0$ & 63.0 & 76.0 & 72.0 & 40.0 & 62.75 \\
        $(0.5, 0.5)$ & $0.5$ & 71.0 & 77.0 & 75.0 & 46.0 & 67.25 \\
        $(0.5, 0.5)$ & $0.7$ & 70.0 & 79.0 & 76.0 & \textbf{47.0} & 68.00 \\
        \bottomrule
    \end{tabular*}
\end{table*}

\begin{table*}[htbp]
    \centering
    \caption{\textbf{Sensitivity to view weights and history decay on RoboTwin~2.0.}
    We report success rates (\%) on the same four tasks as in Table~\ref{tab:robotwin-ablation}, with \emph{10~trials per task}.}
    \label{tab:robotwin-sensitivity1}
    \smallskip
    \small
    \renewcommand{\arraystretch}{1.12}
    \begin{tabular*}{\linewidth}{@{\extracolsep{\fill}}ccccccc}
        \toprule
        \textbf{View weights} ($w$) & \textbf{History decay} ($\lambda$) &
        \textbf{Pot} & \textbf{Basket} & \textbf{Mic} &
        \textbf{Clock} & \textbf{Avg.} \\
        \midrule
        $(0.2, 0.4, 0.4)$ & $0.7$ &
        \textbf{60.0} & \textbf{30.0} & 70.0 & 20.0 & \textbf{45.00} \\
        \midrule
        $(1/3, 1/3, 1/3)$ & $0.7$ &
        50.0 & 20.0 & 70.0 & 20.0 & 40.00 \\
        $(0.4, 0.3, 0.3)$ & $0.7$ &
        \textbf{60.0} & 20.0 & 80.0 & 20.0 & \textbf{45.00} \\
        $(0.6, 0.2, 0.2)$ & $0.7$ &
        \textbf{60.0} & 20.0 & \textbf{90.0} & 10.0 & \textbf{45.00} \\
        \midrule
        $(0.2, 0.4, 0.4)$ & $0.0$ &
        20.0 & 10.0 & 20.0 & 20.0 & 17.50 \\
        $(0.2, 0.4, 0.4)$ & $0.2$ &
        40.0 & 20.0 & 50.0 & \textbf{30.0} & 35.00 \\
        $(0.2, 0.4, 0.4)$ & $0.5$ &
        \textbf{60.0} & 0.0 & 80.0 & \textbf{30.0} & 42.50 \\
        \bottomrule
    \end{tabular*}
\end{table*}

\paragraph{History length, retrieval size, and execution horizon.}
We also examine the effects of history length $L$, the number of retrieved frames $K$, and execution horizon $H$ (Tables~\ref{tab:libero-sensitivity2} and~\ref{tab:robotwin-sensitivity2}).
Notably, PAR tends to benefit from longer observation histories and greater emphasis on past observations (larger $\lambda$) on LIBERO-Long and the RoboTwin~2.0 subset.
This suggests that temporal context may be particularly useful for identifying the current stage of a task in these settings.

\begin{table*}[htbp]
    \centering
    \caption{\textbf{Sensitivity to retrieval and execution settings on LIBERO.}
    We report success rates (\%) over \emph{10 trials per task}.
    Starting from the default settings in the first row, we vary history length ($L$), the number of retrieved frames ($K$), or the execution horizon ($H$) one at a time.}
    \label{tab:libero-sensitivity2}
    \smallskip
    \small
    \renewcommand{\arraystretch}{1.12}
    \begin{tabular*}{\linewidth}{@{\extracolsep{\fill}}cccccccc}
        \toprule
        {\boldmath $L$} & {\boldmath $K$} & {\boldmath $H$} &
        \textbf{Spatial} & \textbf{Object} & \textbf{Goal} &
        \textbf{Long} & \textbf{Avg.} \\
        \midrule
        1 & 3 & 10 & 72.0 & \textbf{83.0} & \textbf{80.0} & 43.0 & 69.50 \\
        \midrule
        0 & 3 & 10 & 63.0 & 76.0 & 72.0 & 40.0 & 62.75 \\
        2 & 3 & 10 & 71.0 & \textbf{83.0} & \textbf{80.0} & 46.0 & \textbf{70.00} \\
        3 & 3 & 10 & 72.0 & 79.0 & \textbf{80.0} & \textbf{48.0} & 69.75 \\
        \midrule
        1 & 1 & 10 & \textbf{73.0} & 78.0 & \textbf{80.0} & 46.0 & 69.25 \\
        1 & 2 & 10 & 71.0 & 79.0 & 77.0 & 37.0 & 66.00 \\
        1 & 4 & 10 & 70.0 & 82.0 & 79.0 & 38.0 & 67.25 \\
        \midrule
        1 & 3 & 15 & 62.0 & 74.0 & 75.0 & 45.0 & 64.00 \\
        1 & 3 & 20 & 59.0 & 77.0 & 72.0 & 45.0 & 63.25 \\
        \bottomrule
    \end{tabular*}
\end{table*}

\begin{table*}[htbp]
    \centering
    \caption{\textbf{Sensitivity to retrieval and execution settings on RoboTwin~2.0.}
    We report success rates (\%) on the same four tasks as in Table~\ref{tab:robotwin-ablation}, with \emph{10~trials per task}.
    Starting from the default settings in the first row, we vary history length ($L$), the number of retrieved frames ($K$), or the execution horizon ($H$) one at a time.}
    \label{tab:robotwin-sensitivity2}
    \smallskip
    \small
    \renewcommand{\arraystretch}{1.12}
    \begin{tabular*}{\linewidth}{@{\extracolsep{\fill}}cccccccc}
        \toprule
        {\boldmath $L$} & {\boldmath $K$} & {\boldmath $H$} &
        \textbf{Pot} & \textbf{Basket} & \textbf{Mic} &
        \textbf{Clock} & \textbf{Avg.} \\
        \midrule
        3 & 3 & 10 & \textbf{60.0} & \textbf{30.0} &
        70.0 & \textbf{20.0} & \textbf{45.00} \\
        \midrule
        0 & 3 & 10 & 20.0 & 10.0 & 20.0 & \textbf{20.0} & 17.50 \\
        1 & 3 & 10 & 30.0 & 10.0 & 30.0 & \textbf{20.0} & 22.50 \\
        2 & 3 & 10 & \textbf{60.0} & 20.0 & 60.0 & 10.0 & 37.50 \\
        4 & 3 & 10 & 50.0 & 20.0 & 70.0 & 10.0 & 37.50 \\
        \midrule
        3 & 1 & 10 & 50.0 & \textbf{30.0} & 60.0 & \textbf{20.0} & 40.00 \\
        3 & 2 & 10 & \textbf{60.0} & \textbf{30.0} &
        60.0 & \textbf{20.0} & 42.50 \\
        3 & 4 & 10 & 50.0 & \textbf{30.0} & 50.0 & \textbf{20.0} & 37.50 \\
        \midrule
        3 & 3 & 15 & \textbf{60.0} & 20.0 & \textbf{80.0} & 10.0 & 42.50 \\
        3 & 3 & 20 & 30.0 & 10.0 & 70.0 & 10.0 & 30.00 \\
        \bottomrule
    \end{tabular*}
\end{table*}

\paragraph{Demonstration selection.}
To examine the sensitivity of PAR to demonstration selection, we construct four disjoint sets of three expert demonstrations for each task (Tables~\ref{tab:libero-sensitivity3} and~\ref{tab:robotwin-demo-sets}).
While average success rates remain relatively stable across demonstration sets on LIBERO, we observe greater variability on the RoboTwin~2.0 subset. This may partly reflect the smaller number of tasks over which success rates are averaged, as well as the greater diversity of object configurations in RoboTwin~2.0.

\begin{table*}[htbp]
    \centering
    \caption{\textbf{Sensitivity to demonstration selection on LIBERO.}
    For each task, we sample four disjoint sets of expert demonstrations (Sets A--D).
    We report success rates (\%) over \emph{10~trials per task} for each set.
    The last two rows report the mean and sample standard deviation across the four sets.}
    \label{tab:libero-sensitivity3}
    \smallskip
    \small
    \renewcommand{\arraystretch}{1.12}
    \begin{tabular*}{\linewidth}{@{\extracolsep{\fill}}lccccc}
        \toprule
        \textbf{Demo set} & \textbf{Spatial} & \textbf{Object} &
        \textbf{Goal} & \textbf{Long} & \textbf{Avg.} \\
        \midrule
        Set A & \textbf{72.0} & 83.0 & \textbf{80.0} &
        \textbf{43.0} & \textbf{69.50} \\
        Set B & 69.0 & 85.0 & 79.0 & 40.0 & 68.25 \\
        Set C & 66.0 & 85.0 & 76.0 & 31.0 & 64.50 \\
        Set D & 68.0 & \textbf{90.0} & 75.0 & 38.0 & 67.75 \\
        \midrule
        \textbf{Mean} & 68.75 & 85.75 & 77.50 & 38.00 & 67.50 \\
        \textbf{Std.} & 2.50 & 2.99 & 2.38 & 5.10 & 2.13 \\
        \bottomrule
    \end{tabular*}
\end{table*}

\begin{table*}[htbp]
    \centering
    \caption{\textbf{Sensitivity to demonstration selection on RoboTwin~2.0.}
    For each task, we sample four disjoint sets of expert demonstrations (Sets A--D).
    We report success rates (\%) over \emph{10~trials per task} for each set.
    The last two rows report the mean and sample standard deviation across the four sets.}
    \label{tab:robotwin-demo-sets}
    \smallskip
    \small
    \renewcommand{\arraystretch}{1.12}
    \begin{tabular*}{\linewidth}{@{\extracolsep{\fill}}lccccc}
        \toprule
        \textbf{Demo set} & \textbf{Pot} & \textbf{Basket} &
        \textbf{Mic} & \textbf{Clock} & \textbf{Avg.} \\
        \midrule
        Set A & 60.0 & \textbf{30.0} & \textbf{70.0} &
        20.0 & \textbf{45.00} \\
        Set B & 30.0 & 20.0 & 40.0 & 20.0 & 27.50 \\
        Set C & 50.0 & 10.0 & 40.0 & \textbf{30.0} & 32.50 \\
        Set D & \textbf{70.0} & 10.0 & 40.0 & 20.0 & 35.00 \\
        \midrule
        \textbf{Mean} & 52.50 & 17.50 & 47.50 & 22.50 & 35.00 \\
        \textbf{Std.} & 17.08 & 9.57 & 15.00 & 5.00 & 7.36 \\
        \bottomrule
    \end{tabular*}
\end{table*}

\clearpage

\section{Discussion}
\label{sec:discussion}

\paragraph{Beyond visual similarity.}
PAR relies solely on visual observations for retrieval.
Incorporating additional information, such as robot proprioception and previously executed actions, could help distinguish visually similar states that require different actions.
Language instructions may also provide useful cues for retrieval, particularly in RoboTwin~2.0, where they can specify which arm to use and which object to manipulate.
Moreover, pixel-based retrieval can be sensitive to task-irrelevant variations in lighting, textures, and distractors.
In such settings, learning a retrieval model that captures the intent and dynamics of demonstrated actions could help identify behaviorally relevant demonstrations~\citep{jang2026ravla}.

\paragraph{Action aggregation and execution.}
PAR uniformly averages the retrieved action chunks at each policy call.
Alternative strategies include weighting each chunk by its retrieval similarity or applying temporal ensembling to overlapping action predictions.
We also occasionally observe a failure mode in RoboTwin~2.0 where PAR retrieves an action chunk with little or no motion.
As the observation remains nearly unchanged, PAR repeatedly retrieves the same chunk, preventing further progress.
Incorporating a mechanism to detect such repetitions and encourage alternative retrievals could help mitigate this issue.

\paragraph{From action replay to action refinement.}
In many failed episodes, the robot exhibits motions consistent with the demonstrated goal but fails to execute them at the precise locations required for task completion.
While PAR can retrieve relevant actions, its ability to compensate for discrepancies between the demonstrated and current scenes is limited.
This limitation may be particularly pronounced in RoboTwin~2.0, where replaying joint-space actions makes it difficult to accommodate differences in object positions and orientations.

One promising direction is to complement retrieval with lightweight adaptation techniques.
For instance, ridge regression offers a closed-form solution for estimating a local mapping from observations to actions using the retrieved demonstration samples.
Alternatively, pretrained tabular in-context learning models could infer this mapping directly from demonstration pairs without parameter updates.

More broadly, nonparametric replay could be integrated with ICIL to leverage the adaptation capabilities of pretrained robot policies.
Retrieved action chunks could serve as action priors that capture the intended behavior, which a pretrained policy could then refine to suit the current scene.

\section{Conclusion}
\label{sec:conclusion}

We investigated how far nonparametric action replay can go in few-shot robot manipulation.
Our experiments demonstrate that a simple pixel-based retrieval policy can achieve competitive performance on LIBERO without any training or learned parameters, while revealing the limitations of direct replay under greater environmental variability in RoboTwin~2.0.
These findings highlight the value of nonparametric replay as a baseline for assessing the generalization demands of few-shot manipulation and as a potential source of action priors for in-context imitation learning.

\clearpage

\bibliographystyle{unsrtnat}
\bibliography{references}

@article{nvidia2025groot,
  title     = {{GR00T N1}: An Open Foundation Model for Generalist Humanoid Robots},
  author    = {{NVIDIA} and Johan Bjorck and Fernando Casta{\~n}eda and Nikita Cherniadev and Xingye Da and Runyu Ding and Linxi ``Jim'' Fan and Yu Fang and Dieter Fox and Fengyuan Hu and Spencer Huang and Joel Jang and Zhenyu Jiang and Jan Kautz and Kaushil Kundalia and Lawrence Lao and Zhiqi Li and Zongyu Lin and Kevin Lin and Guilin Liu and Edith Llontop and Loic Magne and Ajay Mandlekar and Avnish Narayan and Soroush Nasiriany and Scott Reed and You Liang Tan and Guanzhi Wang and Zu Wang and Jing Wang and Qi Wang and Jiannan Xiang and Yuqi Xie and Yinzhen Xu and Zhenjia Xu and Seonghyeon Ye and Zhiding Yu and Ao Zhang and Hao Zhang and Yizhou Zhao and Ruijie Zheng and Yuke Zhu},
  journal   = {arXiv preprint arXiv:2503.14734},
  year      = {2025},
  url       = {https://arxiv.org/abs/2503.14734}
}

@inproceedings{black2025pi05,
  title     = {{$\pi_{0.5}$}: a Vision-Language-Action Model with Open-World Generalization},
  author    = {Black, Kevin and Brown, Noah and Darpinian, James and Dhabalia, Karan and Driess, Danny and Esmail, Adnan and Equi, Michael Robert and Finn, Chelsea and Fusai, Niccolo and Galliker, Manuel Y. and Ghosh, Dibya and Groom, Lachy and Hausman, Karol and ichter, brian and Jakubczak, Szymon and Jones, Tim and Ke, Liyiming and LeBlanc, Devin and Levine, Sergey and Li-Bell, Adrian and Mothukuri, Mohith and Nair, Suraj and Pertsch, Karl and Ren, Allen Z. and Shi, Lucy Xiaoyang and Smith, Laura and Springenberg, Jost Tobias and Stachowicz, Kyle and Tanner, James and Vuong, Quan and Walke, Homer and Walling, Anna and Wang, Haohuan and Yu, Lili and Zhilinsky, Ury},
  booktitle = {Proceedings of The 9th Conference on Robot Learning},
  year      = {2025},
  url       = {https://proceedings.mlr.press/v305/black25a.html}
}

@inproceedings{kim2025oft,
  title     = {Fine-Tuning Vision-Language-Action Models: Optimizing Speed and Success},
  author    = {Moo Jin Kim and Chelsea Finn and Percy Liang},
  booktitle = {Proceedings of Robotics: Science and Systems},
  year      = {2025},
  url       = {https://www.roboticsproceedings.org/rss21/p017.html}
}

@inproceedings{ye2026dreamzero,
  title     = {World Action Models are Zero-shot Policies},
  author    = {Seonghyeon Ye and Yunhao Ge and Kaiyuan Zheng and Shenyuan Gao and Sihyun Yu and George Kurian and Suneel Indupuru and You Liang Tan and Chuning Zhu and Jiannan Xiang and Ayaan Naveed Malik and Kyungmin Lee and William Liang and Nadun Ranawaka Arachchige and Jiasheng Gu and Yinzhen Xu and Guanzhi Wang and Fengyuan Hu and Avnish Narayan and Johan Bjorck and Jing Wang and Gwanghyun Kim and Dantong Niu and Ruijie Zheng and Yuqi Xie and Jimmy Wu and Qi Wang and Ryan Julian and Danfei Xu and Yilun Du and Yevgen Chebotar and Scott Reed and Jan Kautz and Yuke Zhu and Linxi Fan and Joel Jang},
  booktitle = {Conference on Robot Learning (CoRL)},
  year      = {2026},
  url       = {https://arxiv.org/abs/2602.15922}
}

@inproceedings{kim2026cosmospolicy,
  title     = {{Cosmos Policy}: Fine-Tuning Video Models for Visuomotor Control and Planning},
  author    = {Kim, Moo Jin and Gao, Yihuai and Lin, Tsung-Yi and Lin, Yen-Chen and Ge, Yunhao and Lam, Grace and Liang, Percy and Song, Shuran and Liu, Ming-Yu and Finn, Chelsea and Gu, Jinwei},
  booktitle = {International Conference on Learning Representations (ICLR)},
  year      = {2026},
  url       = {https://proceedings.iclr.cc/paper_files/paper/2026/hash/748becc400a57c0e31cfe6a2e7951467-Abstract-Conference.html}
}

@inproceedings{li2026causal,
  title     = {Causal World Modeling for Robot Control},
  author    = {Lin Li and Qihang Zhang and Yiming Luo and Shuai Yang and Ruilin Wang and Luyao Zhang and Mingrui Yu and Zelin Gao and Nan Xue and Boyu Zhou and Xing Zhu and Mingyu Ding and Yujun Shen and Yinghao Xu},
  booktitle = {Proceedings of Robotics: Science and Systems},
  year      = {2026},
  url       = {https://www.roboticsproceedings.org/rss22/p016.html}
}

@article{fang2025intention,
  title     = {From Intention to Execution: Probing the Generalization Boundaries of Vision-Language-Action Models},
  author    = {Irving Fang and Juexiao Zhang and Shengbang Tong and Chen Feng},
  journal   = {arXiv preprint arXiv:2506.09930},
  year      = {2025},
  url       = {https://arxiv.org/abs/2506.09930}
}

@inproceedings{fei2026liberoplus,
  title     = {{LIBERO-Plus}: A Progressive Robustness Benchmark for Visual-Language-Action Models},
  author    = {Fei, Senyu and Wang, Siyin and Shi, Junhao and Dai, Zihao and Cai, Jikun and Qian, Pengfang and Ji, Li and He, Xinzhe and Zhang, Shiduo and Fei, Zhaoye and Fu, Jinlan and Gong, Jingjing and Qiu, Xipeng},
  booktitle = {Proceedings of the IEEE/CVF Conference on Computer Vision and Pattern Recognition (CVPR)},
  year      = {2026},
  url       = {https://openaccess.thecvf.com/content/CVPR2026/papers/Fei_LIBERO-Plus_A_Progressive_Robustness_Benchmark_for_Visual-Language-Action_Models_CVPR_2026_paper.pdf}
}

@article{zhang2026wam,
  title     = {Do World Action Models Generalize Better than {VLAs}? A Robustness Study},
  author    = {Zhanguang Zhang and Zhiyuan Li and Behnam Rahmati and Rui Heng Yang and Yintao Ma and Amir Rasouli and Sajjad Pakdamansavoji and Yangzheng Wu and Lingfeng Zhang and Tongtong Cao and Feng Wen and Xinyu Wang and Xingyue Quan and Yingxue Zhang},
  journal   = {arXiv preprint arXiv:2603.22078},
  year      = {2026},
  url       = {https://arxiv.org/abs/2603.22078}
}

@inproceedings{sridhar2025ricl,
  title     = {{RICL}: Adding In-Context Adaptability to Pre-Trained Vision-Language-Action Models},
  author    = {Sridhar, Kaustubh and Dutta, Souradeep and Jayaraman, Dinesh and Lee, Insup},
  booktitle = {Proceedings of The 9th Conference on Robot Learning},
  year      = {2025},
  url       = {https://proceedings.mlr.press/v305/sridhar25a.html}
}

@inproceedings{jang2026ravla,
  title     = {{RA-VLA}: Retrieval-Augmented {VLA} for Test-Time Adaptation},
  author    = {Jang, Sanghwan and Jeon, Minjin and Kim, Minsoo and Choi, Seong Jin and Kim, Dongha and Yu, Hwanjo},
  booktitle = {Proceedings of the 43rd International Conference on Machine Learning},
  year      = {2026},
  url       = {https://proceedings.mlr.press/v306/jang26c.html}
}

@article{kang2026bridge,
  title     = {Bind-and-Reconstruct Post-Training for {VLA} In-Context Learning},
  author    = {Taewook Kang and Minjae Lee and Minjae Lee and Jonghyun Choi},
  journal   = {arXiv preprint arXiv:2612.14355},
  year      = {2026},
  url       = {https://arxiv.org/abs/2612.14355}
}

@inproceedings{he2026demystifying,
  title     = {Demystifying Robot Diffusion Policies: Action Memorization and a Simple Lookup Table Alternative},
  author    = {He, Chengyang and Liu, Xu and Camps, Gadiel Mark Sznaier and Bruno, Joseph and Sartoretti, Guillaume Adrien and Schwager, Mac},
  booktitle = {The Fourteenth International Conference on Learning Representations},
  year      = {2026},
  url       = {https://proceedings.iclr.cc/paper_files/paper/2026/hash/122ea6470232ee5e79a2649243348005-Abstract-Conference.html}
}

@article{grachev2026knn,
  title     = {How Much of Your {VLA} Is {kNN}},
  author    = {Denis Grachev and Damien LaRocque and Omar Moured},
  journal   = {arXiv preprint arXiv:2611.13160},
  year      = {2026},
  url       = {https://arxiv.org/abs/2611.13160}
}

@inproceedings{liu2023libero,
  title     = {{LIBERO}: Benchmarking Knowledge Transfer for Lifelong Robot Learning},
  author    = {Liu, Bo and Zhu, Yifeng and Gao, Chongkai and Feng, Yihao and Liu, Qiang and Zhu, Yuke and Stone, Peter},
  booktitle = {Advances in Neural Information Processing Systems},
  year      = {2023},
  url       = {https://papers.neurips.cc/paper_files/paper/2023/hash/8c3c666820ea055a77726d66fc7d447f-Abstract-Datasets_and_Benchmarks.html}
}

@inproceedings{chen2026robotwin,
  title     = {{RoboTwin 2.0}: A Scalable Data Generator and Benchmark with Strong Domain Randomization for Robust Bimanual Robotic Manipulation},
  author    = {Chen, Tianxing and Chen, Zanxin and Chen, Baijun and Cai, Zijian and Liu, Yibin and Li, Zixuan and Liang, Qiwei and Lin, Xianliang and Ge, Yiheng and Gu, Zhenyu and Deng, Weiliang and Guo, Yubin and Nian, Tian and Xie, Xuanbing and Chen, Qiangyu and Su, Kailun and Xu, Tianling and Liu, Guodong and Hu, Mengkang and Gao, Huan-Ang and Wang, Kaixuan and Liang, Zhixuan and Qin, Yusen and Yang, Xiaokang and Luo, Ping and Mu, Yao},
  booktitle = {Proceedings of the 43rd International Conference on Machine Learning},
  year      = {2026},
  url       = {https://proceedings.mlr.press/v306/chen26j.html}
}


\clearpage
\appendix

\section{Task Categorization in RoboTwin 2.0}
\label{app:robotwin-categories}

For our analysis, we group the 50 tasks in RoboTwin~2.0 into four categories based on their primary manipulation requirements.
Although some tasks share characteristics across categories, we assign each task to a single category.
Table~\ref{tab:robotwin-categories} lists the tasks in each category.

\begin{table*}[htbp]
    \centering
    \caption{\textbf{Task categorization in RoboTwin~2.0.}}
    \label{tab:robotwin-categories}
    \smallskip
    \small
    \renewcommand{\arraystretch}{1.12}
    \begin{tabular*}{\linewidth}{@{\extracolsep{\fill}}lll}
        \toprule
        \multicolumn{3}{@{}l@{}}{\makebox[9em][l]{\textbf{Direct} (16)}Moving, placing, or reorienting an object.} \\
        \addlinespace[2pt]
        \texttt{adjust\_bottle}             & \texttt{place\_a2b\_right}          & \texttt{place\_object\_scale} \\
        \texttt{move\_can\_pot}             & \texttt{place\_container\_plate}    & \texttt{place\_object\_stand} \\
        \texttt{move\_pillbottle\_pad}      & \texttt{place\_empty\_cup}          & \texttt{place\_phone\_stand} \\
        \texttt{move\_playingcard\_away}    & \texttt{place\_fan}                 & \texttt{place\_shoe} \\
        \texttt{move\_stapler\_pad}         & \texttt{place\_mouse\_pad}          & \texttt{rotate\_qrcode} \\
        \texttt{place\_a2b\_left}           &                                     & \\
        \midrule
        \multicolumn{3}{@{}l@{}}{\makebox[9em][l]{\textbf{Sequential} (13)}Performing multiple manipulation steps in sequence.} \\
        \addlinespace[2pt]
        \texttt{blocks\_ranking\_rgb}       & \texttt{place\_can\_basket}         & \texttt{stack\_blocks\_three} \\
        \texttt{blocks\_ranking\_size}      & \texttt{place\_cans\_plasticbox}    & \texttt{stack\_blocks\_two} \\
        \texttt{hanging\_mug}               & \texttt{place\_dual\_shoes}         & \texttt{stack\_bowls\_three} \\
        \texttt{place\_bread\_basket}       & \texttt{place\_object\_basket}      & \texttt{stack\_bowls\_two} \\
        \texttt{place\_burger\_fries}       &                                     & \\
        \midrule
        \multicolumn{3}{@{}l@{}}{\makebox[9em][l]{\textbf{Bimanual} (10)}Coordinating both arms to manipulate one or more objects.} \\
        \addlinespace[2pt]
        \texttt{grab\_roller}               & \texttt{pick\_diverse\_bottles}     & \texttt{put\_bottles\_dustbin} \\
        \texttt{handover\_block}            & \texttt{pick\_dual\_bottles}        & \texttt{put\_object\_cabinet} \\
        \texttt{handover\_mic}              & \texttt{place\_bread\_skillet}      & \texttt{scan\_object} \\
        \texttt{lift\_pot}                  &                                     & \\
        \midrule
        \multicolumn{3}{@{}l@{}}{\makebox[9em][l]{\textbf{Functional} (11)}Operating objects or using tools for their intended purposes.} \\
        \addlinespace[2pt]
        \texttt{beat\_block\_hammer}        & \texttt{open\_laptop}               & \texttt{shake\_bottle\_horizontally} \\
        \texttt{click\_alarmclock}          & \texttt{open\_microwave}            & \texttt{stamp\_seal} \\
        \texttt{click\_bell}                & \texttt{press\_stapler}             & \texttt{turn\_switch} \\
        \texttt{dump\_bin\_bigbin}          & \texttt{shake\_bottle}              & \\
        \bottomrule
    \end{tabular*}
\end{table*}


\end{document}